\documentclass[]{spie}
\RequirePackage[T1]{fontenc}

\usepackage{amsmath,amsfonts,amssymb,booktabs,graphicx}
\usepackage{xurl}
\usepackage[hidelinks]{hyperref}
\graphicspath{{figures/}}
\title{Learning to find printed layers in concrete point clouds}
\author[a]{Honghui Du}
\author[a]{Binyao Guo}
\author[b]{Yushu Pan}
\affil[a]{Department of Civil, Environmental, and Geo-Engineering, University of Minnesota, Minneapolis, MN, USA}
\affil[b]{Department of Computer Science, Columbia University, New York, NY, USA}
\authorinfo{E-mail: du000211@umn.edu; guo00544@umn.edu; yp2602@columbia.edu}
\hypersetup{pdfauthor={Honghui Du, Binyao Guo, Yushu Pan},pdftitle={Learning to find printed layers in concrete point clouds}}
\begin{document}
\maketitle
\begin{abstract}
Wider adoption of 3D concrete printing in construction calls for systematic quality assessment throughout layer-by-layer fabrication. Measurements of individual layers are needed to assess geometric consistency and track changes during printing, making boundary identification a basic requirement for automated inspection. We learn horizontal boundaries from manual boundary annotations and shape profiles of aligned structure-from-motion point clouds. The dataset comprises 96 scans from 26 specimens, with 141 internal boundaries in 70 multi-layer scans. Given a known layer count, Extra-Trees reduces boundary MAE by 31.8\% against mean training positions (0.689 to 0.470 original coordinate units), improving on 23 of 26 held-out specimens. Dice agreement is 95.42\% versus 93.47\%, evaluated within manual outer limits. Model rankings change with unseen shapes and higher layer counts; smaller boundary errors do not always improve thickness measurements. The method supports repeated layer measurement, but physical scale and curved-seam accuracy remain unverified.
\end{abstract}

\section{Introduction}
Construction use of 3D concrete printing requires assessment of deposited material and geometry~\cite{buswell2018,wolfs2024quality}. Lower layers support fresh material as their strength develops~\cite{perrot2016,wolfs2018}. Locating layer boundaries enables measurements of geometric consistency and changes during fabrication.

\begin{figure}[!htb]
\begin{minipage}[t]{.58\linewidth}\vspace{0pt}
\centering
\includegraphics[width=\linewidth]{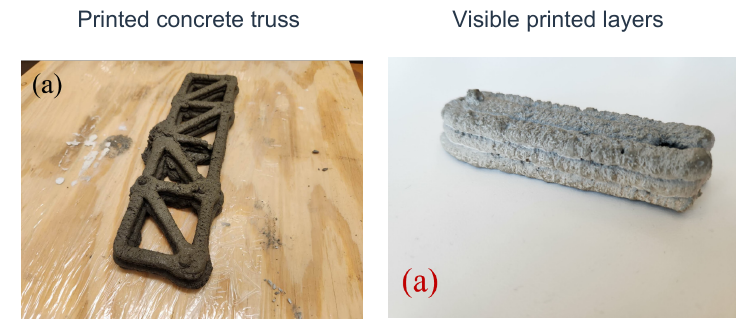}
\caption{Truss and beam layers from the thesis~\cite{guo2023}, Figs.~3.4(a) and 3.15(a). These examples have no assigned G/Q/P codes.}
\label{fig:physical}
\end{minipage}
\hfill
\begin{minipage}[t]{.36\linewidth}\vspace{0pt}
\centering
\includegraphics[width=\linewidth]{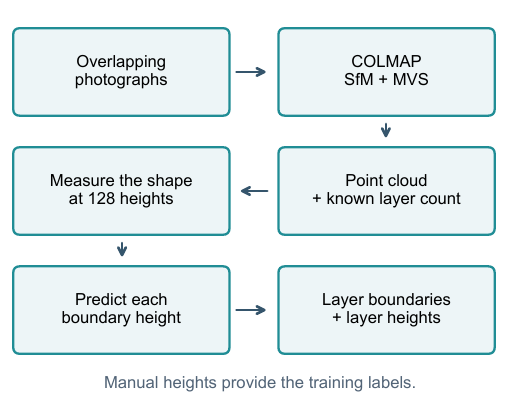}
\caption{SfM/MVS and boundary prediction. Training uses aligned point clouds and manual boundary heights. Prediction uses an aligned point cloud and a known layer count.}
\label{fig:workflow}
\end{minipage}
\end{figure}

Manual marking limits repeated measurement. We learn horizontal boundary heights from point clouds and manual boundary annotations from the source thesis~\cite{guo2023}, given a known layer count. Figure~\ref{fig:physical} shows physical examples; testing excludes every scan of each test specimen.

\begin{figure}[!htb]
\centering
\includegraphics[width=.88\linewidth]{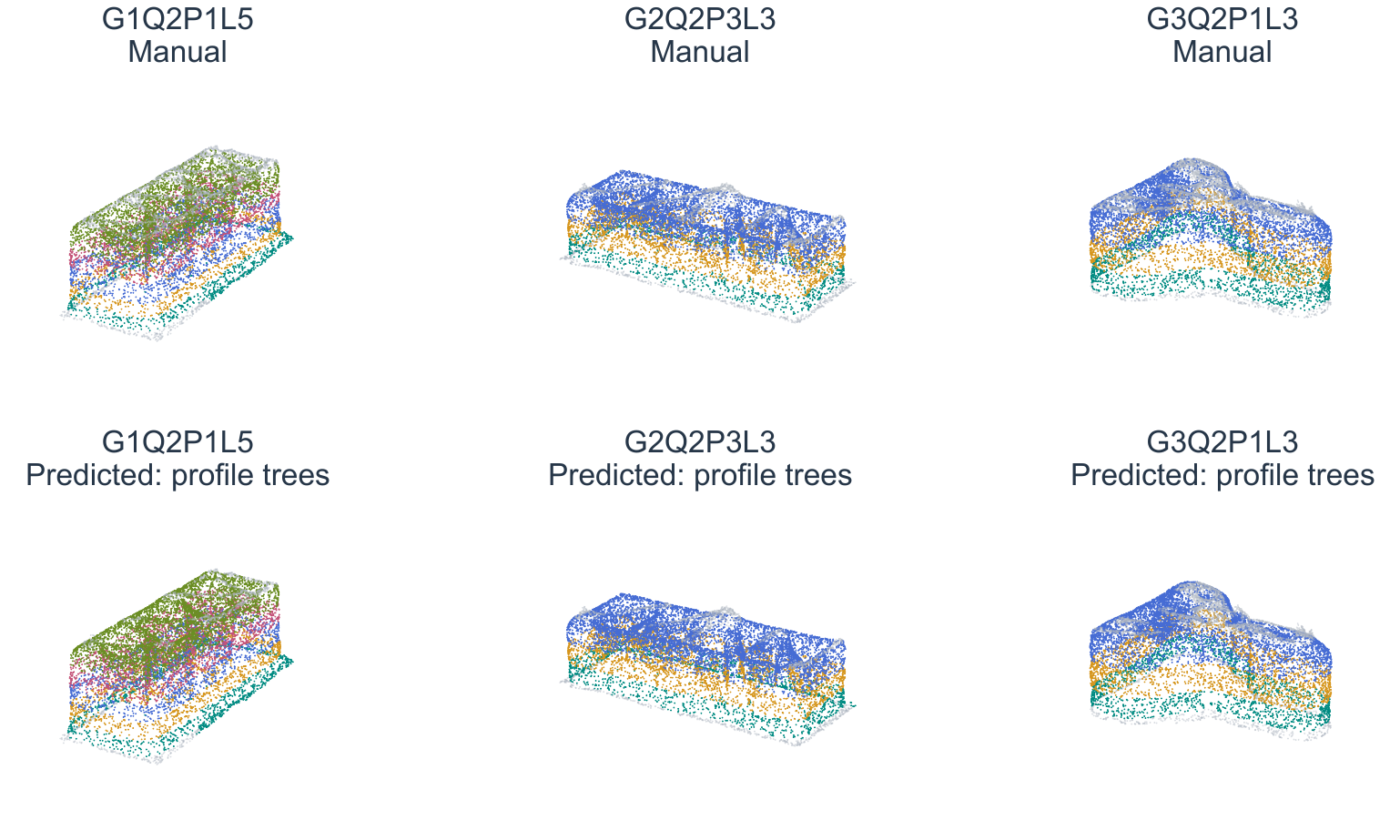}
\caption{Manual (top) and held-out predictions (bottom) for the lowest-P Q2 specimen of each shape at its final stage, selected independently of prediction errors. Grey points lie outside each set of outer limits. Labels use horizontal planes; displayed height is scaled threefold.}
\label{fig:clouds}
\end{figure}

The model predicts ordered boundary heights, including outer limits, from aligned clouds (Fig.~\ref{fig:clouds}). Adjacent heights give thickness.

\section{Related work}
Prior inspection work covers standard test parts~\cite{buswell2022benchmark}, in-line layer profiles~\cite{versteege2025geometry}, image-based layer geometry~\cite{cui2025}, learned thickness versus manual tracing~\cite{seo2025}, and filament segmentation through virtual point-cloud images~\cite{mawas2025filament}. Material and process data can also support quality prediction~\cite{hammoud2026}, and mechanics-based simulations require constitutive and loading information~\cite{du2024nim}. Physics-informed models also depend on the governing equations, as in models of density-driven flow in porous media~\cite{du2023flow}. Our study focuses on horizontal layer boundaries in the reconstructed geometry.

PointNet~\cite{qi2017pointnet}, local geometric networks~\cite{qi2017pointnetpp,wang2019dgcnn}, PointNeXt~\cite{qian2022pointnext}, and Point Transformer V3~\cite{wu2024} learn point-cloud representations. With 26 specimens, we test profile-based Extra-Trees~\cite{geurts2006} and small CNNs; larger networks need not excel on small feature datasets~\cite{grinsztajn2022}.

Sparse point labels reduce annotation effort~\cite{xu2020weak}; our heights define complete horizontal divisions. Grouped validation accounts for related observations~\cite{roberts2017cv} and avoids leakage~\cite{kapoor2023}. Like excluded-event flood-model tests~\cite{feng2025flood}, our excluded-specimen/shape tests assess transfer beyond related training observations.

\section{Data and manual labels}
The source thesis describes photographic acquisition~\cite{guo2023}. Each scan is a point cloud of one printing stage reconstructed with COLMAP SfM~\cite{schoenberger2016sfm} and dense MVS~\cite{schoenberger2016mvs}, with background points removed.

The dataset comprises 26 specimens in three shape groups (Table~\ref{tab:data}). L3 denotes a scan containing three printed layers. G1 specimens have five successive scans; G2/G3 have three.

\begin{table}[!htb]
\setlength{\belowcaptionskip}{3pt}
\caption{Available scans and labels. A physical layer can be measured again at a later printing stage.}
\label{tab:data}\centering
\begin{tabular}{lrrrr}
\toprule
Group & Samples & Scans & Internal & Layer\\
 & & & boundaries & heights\\
\midrule
G1 & 9 & 45 & 90 & 135\\
G2 & 8 & 24 & 24 & 48\\
G3 & 9 & 27 & 27 & 54\\
\midrule
Total & 26 & 96 & 141 & 237\\
\bottomrule
\end{tabular}
\end{table}

For $K$ layers, ordered manual heights $b_0,\ldots,b_K$ define $K-1$ internal boundaries and $K$ thicknesses. We use the original manual annotations after excluding three empty entries and one duplicate.

The 96 scans contain 9,383,587 points. G1Q2P2L1/L2 have identical XYZ coordinates and always remain in the same split. A sensitivity test removes their entire specimen and retrains.

Labels are horizontal planes without repeated operator annotations. Original coordinate units are not verified millimetres. G/Q/P and specimen identity are excluded from inputs.

\section{Method}
Figure~\ref{fig:workflow} summarises the measurement and prediction steps.

\subsection{Point-cloud preparation}
Scans are vertically aligned. DBSCAN retains the largest cluster (minimum count five; radius $\max(0.8,2d_5)$, where $d_5$ is median fifth-neighbour distance). This label-free cleaning retains 9,353,431 points.

Let $z_0$ and $z_1$ be the 0.5th and 99.5th percentiles of the remaining point heights. We scale height as
\begin{equation}
u=(z-z_0)/H,\qquad H=z_1-z_0.
\end{equation}
The manual bottom and top are not used in this step. We also measure horizontal widths along the cloud's two principal axes.

\subsection{Measurements along the cloud height}
At 128 evenly spaced normalised heights, local windows provide eight measurements: point density, cross-section area, two horizontal widths, two statistics of vertical normals, and two statistics of radial distance. Area, widths, and radial distance are normalised by horizontal principal-axis spans $S_1,S_2$. Three derivatives of area and widths give 11 profile channels.

Missing windows are linearly interpolated, profiles Gaussian-smoothed, and density log-transformed. Appendix~\ref{app:implementation} specifies windows, quantiles, sampling indices, and filters.

The five overall features are $H,S_1,S_2,H/S_1,S_2/S_1$. None of these calculations uses a manual boundary height.

Manual boundaries need not coincide with area minima; reconstruction gaps can create unrelated minima. Figure~\ref{fig:profiles} in Appendix~\ref{app:implementation} shows example profiles.

\subsection{Predicting boundary heights}
For boundary $j\in\{0,\ldots,K\}$, we learn a correction to equal spacing $j/K$, in expected-layer-height units:
\begin{equation}
r_j=K\left(\frac{b_j-z_0}{H}-\frac{j}{K}\right).
\end{equation}
At $v=j/K$, boundary features are $[v,K/5,\mathbf{1}_{j=0},\mathbf{1}_{j=K},v(1-v),1/K]$. Five overall features and 37 samples per profile channel (32 global and five near the initial boundary) give $6+5+11(32+5)=418$ inputs.

\emph{Profile trees} use Extra-Trees~\cite{geurts2006} (200 trees, leaf size three, 80\% features per split, seed 2026) with equally weighted boundary rows. Predictions $\hat u_j=j/K+\hat r_j/K$ are sorted, reassigning crossed boundaries without clipping or minimum gaps. Heights are $\hat b_j=z_0+H\hat u_j$; thicknesses are $\hat h_j=\hat b_j-\hat b_{j-1}$.

\subsection{Neural comparisons}
The fixed-output CNN (15,590 parameters) uses three 1D convolutions (16/24/24 channels, kernel five, dilation 1/2/4), GELU, pooling to eight positions, and a 48-unit layer combining profiles, overall features, and count. Six outputs predict boundary corrections; loss mask $\mathbf{1}_{j\leq K}$ excludes unused indices. G2/G3 give no labels for outputs 4/5, which are used at five-layer G1 testing. The shared-output CNN (15,585 parameters) uses the same encoder plus boundary features to predict one correction at a time, so all positions train one output.

Both use smooth L1 loss, AdamW, 200 epochs, seeds 2026--2028, training-only standardisation, zero-initialised outputs, and equal specimen weighting. Sorting matches the tree method. Complete optimisation settings and loss aggregation are given in Appendix~\ref{app:implementation}.

\section{Evaluation}
\subsection{Training and test sets}
The \emph{new-specimen test} trains on 25 specimens and predicts the remaining one, repeated 26 times. The \emph{mixed-count group test} trains on two shapes and tests the third at all stages. No test-specimen scan enters training~\cite{kapoor2023}. All 96 scans supply labels; primary scores use 70 multi-layer scans (141 internal boundaries, 211 thicknesses). The other 26 lack internal boundaries.

Baselines are equal spacing, area minima within $0.4/K$ of initial positions, mean training positions by stage, ridge regression (penalty 100), and size-only trees. Missing-stage mean positions interpolate from the closest available stage, affecting G1 counts four/five when G1 is excluded.

The \emph{common-count test} uses counts two/three for training and testing: 52 scans, with 18/16/18 excluded G1/G2/G3 scans; every tested CNN output receives labels. The \emph{count-extrapolation test} trains on 51 G2/G3 scans (counts one--three) and tests 18 G1 scans (four/five). It changes both shape and count.

Model and analysis choices were developed using this dataset. Dice and relative thickness error were added after the preliminary analysis. We therefore treat the evaluation as exploratory.

\subsection{Error measures}
Internal-boundary MAE is averaged within scans, then within specimens, then across specimens (26 in the main test). This equal specimen weighting also applies to overlap and thickness scores, unlike tree training.

\textbf{Layer overlap (Dice).} Let $A_j$ and $B_j$ be the points assigned to layer $j$ by the manual and predicted internal boundaries. We calculate
\begin{equation}
D_j=\frac{2|A_j\cap B_j|}{|A_j|+|B_j|}.
\end{equation}
Dice is averaged over layers and reported as a percentage. IoU is $|A_j\cap B_j|/|A_j\cup B_j|$; for one layer, Dice is $2\mathrm{IoU}/(1+\mathrm{IoU})$, so the measures are related~\cite{taha2015}. Both use cloud points, not rendered pixels.

Overlap uses only points between manual bottom/top heights, which are not model inputs. Predicted internal boundaries divide this range; Dice excludes outer-limit errors, whereas thickness includes them.

\textbf{Error limits and relative thickness.} We report the fraction of internal boundary errors within 0.5, 1, and 2 coordinate units. These are not verified printing tolerances. Relative thickness error is $100|\hat h_j-h_j|/h_j$, averaged as above and reported alongside absolute MAE.

All metrics within a test protocol use the same predictions.

\section{Results}
\subsection{Boundary predictions on new specimens}
\begin{figure}[!htb]
\centering
\includegraphics[width=.90\linewidth]{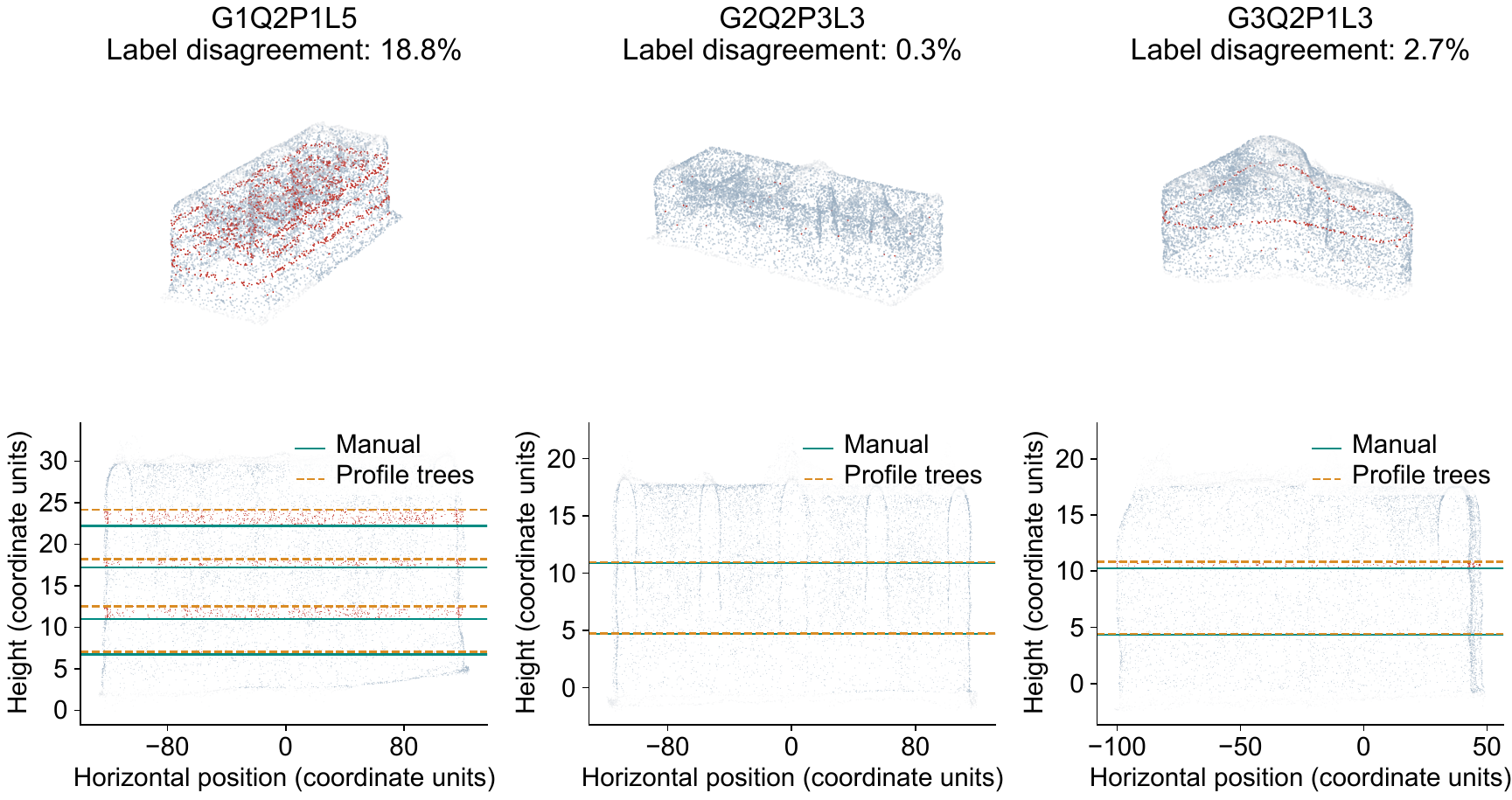}
\caption{Top: label disagreement (red), agreement (grey-blue), and points outside manual limits (pale grey). Percentages use all retained in-range points, unlike layer-averaged Dice. Bottom: manual (solid) and predicted (dashed) boundaries. 3D views sample real points and triple displayed height.}
\label{fig:disagreement}
\end{figure}

Profile trees improve on average positions for 23/26 specimens, reducing MAE by 31.8\% and increasing Dice by 1.95 points (Table~\ref{tab:percent}); IoU is 91.71\%. Figure~\ref{fig:disagreement} maps label disagreements within manual outer limits.

\begin{table}[!htb]
\setlength{\belowcaptionskip}{3pt}
\caption{New-specimen results with equal specimen weights. MAE uses original coordinate units. Dice uses manual outer limits; Within 1 counts boundaries within one unit; relative error measures thickness. CNN values average three runs.}
\label{tab:percent}\label{tab:errors}\centering
\begin{tabular}{lrrrrr}
\toprule
Method & Boundary & Thickness & Dice & Within 1 & Relative\\
 & MAE $\downarrow$ & MAE $\downarrow$ & (\%) $\uparrow$ & (\%) $\uparrow$ & error (\%) $\downarrow$\\
\midrule
Equal spacing & 1.778 & 1.816 & 84.98 & 33.33 & 34.71\\
Area minima & 3.309 & 2.812 & 67.75 & 37.98 & 51.39\\
Average positions & 0.689 & 0.679 & 93.47 & 71.88 & 13.05\\
Linear model & 0.617 & 0.611 & 94.29 & 84.21 & 11.81\\
Size-only trees & 0.601 & 0.494 & 94.05 & 80.45 & 9.77\\
Profile trees & 0.470 & 0.551 & \textbf{95.42} & 90.22 & 10.33\\
Fixed-output CNN & \textbf{0.457} & \textbf{0.484} & 95.33 & \textbf{90.33} & \textbf{9.46}\\
\bottomrule
\end{tabular}
\end{table}

Profile trees place 64.66\%, 90.22\%, and 98.56\% of boundaries within 0.5, 1, and 2 units, respectively, with equal specimen weights. Pooling all 141 boundaries gives 84.40\% within one unit because G1 has more boundaries and larger errors.

Profiles improve boundary MAE over size-only trees but worsen absolute and relative thickness error (Table~\ref{tab:errors}). Boundary errors $e_j=\hat b_j-b_j$ give thickness error $e_j-e_{j-1}$: neighbouring and outer-limit errors determine thickness accuracy.

\subsection{Unseen shapes and higher layer counts}
At common counts (Table~\ref{tab:common}), the fixed CNN beats profile trees on G1 but fails on G3, where mean positions also beat profile trees. No model is uniformly best.

\begin{table}[!htb]
\setlength{\belowcaptionskip}{3pt}
\caption{Additional boundary-MAE tests (original coordinate units). Common-count folds use only two- and three-layer scans in both training and testing. Extrapolation uses G2/G3 counts one to three for training and G1 counts four/five for testing, so geometry also changes. CNN values are mean $\pm$ sample standard deviation over three seeds, not confidence intervals.}
\label{tab:common}\centering
\begin{tabular}{lrrrr}
\toprule
 & \multicolumn{3}{c}{Common counts: held-out group} & G1 four/five layers\\
Method & G1 (9 specimens) & G2 (8 specimens) & G3 (9 specimens) & (9 specimens)\\
\midrule
Average positions & 0.918 & 0.668 & 0.638 & 0.859\\
Size-only trees & 0.818 & 0.404 & 1.088 & 0.679\\
Profile trees & 0.729 & 0.295 & 0.723 & 0.708\\
Fixed-output CNN & 0.673$\pm$0.076 & 0.391$\pm$0.044 & 5.166$\pm$1.851 & 0.749$\pm$0.044\\
Shared-output CNN & 0.985$\pm$0.108 & 0.331$\pm$0.061 & 15.072$\pm$2.196 & 0.601$\pm$0.054\\
\bottomrule
\end{tabular}
\end{table}

At counts four/five, shared-output CNNs beat profile trees and fixed outputs (Table~\ref{tab:common}). Fixed outputs 4/5 lack labels and retain zero corrections before sorting, but this alone does not explain errors. Shared supervision also fails on common-count G3; its cause remains unresolved.

In the mixed-count test, profile-tree MAE is 0.590 and fixed-CNN MAE is $2.535\pm0.531$; tree Dice is 94.01\%. On new specimens, fixed-CNN MAE is $0.457\pm0.007$ versus tree MAE 0.470. Rankings therefore depend on test conditions.

\subsection{Variation between specimens and a failure case}
Resampling 26 specimen results 10,000 times gives mean improvement 0.219 units over average positions and descriptive 95\% interval [0.132, 0.307]. This omits model-development uncertainty~\cite{cawley2010}. Removing the duplicate-coordinate specimen and retraining gives tree MAE 0.461.

\begin{figure}[!htb]
\centering
\includegraphics[width=.90\linewidth]{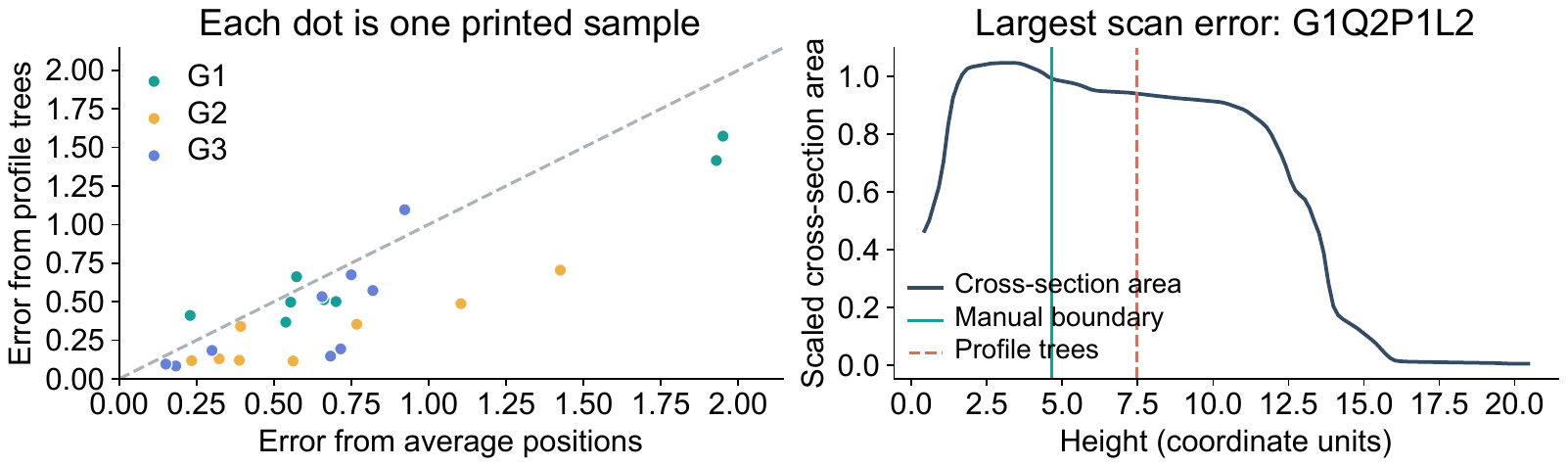}
\caption{Left: specimen boundary MAE; points below the diagonal favour profile trees. Right: the largest error among the held-out scans, with manual (solid) and predicted (dashed) boundaries.}
\label{fig:failure}
\end{figure}

New-specimen tree MAEs are 0.697, 0.296, and 0.397 for G1, G2, and G3, respectively. The worst scan, G1Q2P1L2, has error 2.844 and one predicted boundary above its corresponding manual height (Fig.~\ref{fig:failure}). The cause of the discrepancy remains uncertain.

\subsection{Thickness changes between stages}
Across 70 pairs of scans from consecutive printing stages in 26 specimens, we compared thickness changes for layers present in both scans of each pair, yielding 141 layer-level comparisons. Thickness-change MAE is 0.589 for profile trees, 0.713 for average positions, and 1.251 for equal spacing. Figure~\ref{fig:tracking} in Appendix~\ref{app:tracking} shows agreement in G3 and a stage-two failure in G1. Alignment, scale, and marking also vary between scans, so differences cannot all be attributed to compression.

\section{Discussion and limitations}
Relating layer geometry to material performance requires additional evidence. Versteege et al.~\cite{versteege2026mapping} combine in-line measurements with destructive tests. Linking the measured layer geometry to material response would require reliable timestamps, calibrated geometry, and independent material measurements. For example, inverse material identification can use strain observations~\cite{du2025hyper}.

Learning history-dependent material response requires stress--strain histories~\cite{mozaffar2019plasticity,guo2025hano}, and learned inverse priors require representative field data~\cite{lin2025diffusion}. Solver-supervised inverse design requires a suitable forward model, as illustrated by work on wave propagation~\cite{du2026jaxwave}.

Aligned clouds, known counts, and horizontal labels restrict use: curved seams and calibrated tolerances remain untested, and Dice excludes outer-limit errors. Independent operator re-marking should include representative scans and large disagreements.

All specimens informed model/analysis choices, and bootstrap intervals exclude selection uncertainty. Only three shapes are available; higher-count tests also change shape. A fixed method needs testing on independent specimens or nested specimen-grouped validation.

\section{Conclusion}
Automated boundary identification supports systematic assessment of printed-layer geometry. Learning from manual boundary annotations improves boundary MAE by 31.8\% over average positions on new specimens. Its benefit depends on the measurement target: thickness and unseen-shape tests can favour other models. Independent annotations, calibrated scale, and new specimens are needed to assess physical seam and dimensional accuracy.

\appendix
\section{Implementation details}
\label{app:implementation}
\subsection{Point-cloud preparation}
The scans are aligned with the layer-stacking direction along the vertical axis. We use DBSCAN to remove detached groups of points and retain the largest group. The minimum sample count is five. The neighbourhood radius is the larger of 0.8 coordinate units and twice the median distance to the fifth neighbour, estimated using every twentieth point. The adaptive radius accommodates differences in point spacing between clouds. The rule uses no manual heights and retains 9,353,431 points.

Let $z_0$ and $z_1$ be the 0.5th and 99.5th percentiles of the remaining point heights. We scale height as
\begin{equation}
u=(z-z_0)/H,\qquad H=z_1-z_0.
\end{equation}
The manual bottom and top are not used in this step. We also measure horizontal widths along the cloud's two principal axes.

\subsection{Measurements along the cloud height}
We subtract the horizontal median and find the principal horizontal axes. Let $S_1,S_2$ be the spans between the 1st and 99th percentiles along those axes. At each height $u_i=i/127$, $i=0,\ldots,127$, we use points within $|u-u_i|\leq1.5/127$ to calculate eight measurements. These are density $128n_i/(3N)$, convex-hull area divided by $S_1S_2$, and two widths between the 5th and 95th percentiles divided by $S_1,S_2$. Here, $n_i$ is the number of points in the window and $N$ is the number in the retained cloud. The remaining measurements are the mean and 90th percentile of $|n_z|$, and the median and 90th percentile of $\sqrt{(x'/S_1)^2+(y'/S_2)^2}$. Here, $n_z$ is the vertical component of the supplied surface normal, and $x',y'$ are coordinates along the principal horizontal axes.

A window with fewer than 12 points is treated as missing. We fill missing values by linear interpolation along each channel, extending the nearest available value at an endpoint. We smooth the eight channels with a Gaussian filter of standard deviation one grid step and reflected edges, then transform density with $\log(1+x)$. Three more channels describe changes in area and the two widths: we apply first Gaussian derivatives to their smoothed values, again with standard deviation one, and multiply by 128.

The five overall features are $H,S_1,S_2,H/S_1,S_2/S_1$. None of these calculations uses a manual boundary height.

\begin{figure}[!htb]
\centering
\includegraphics[width=.94\linewidth]{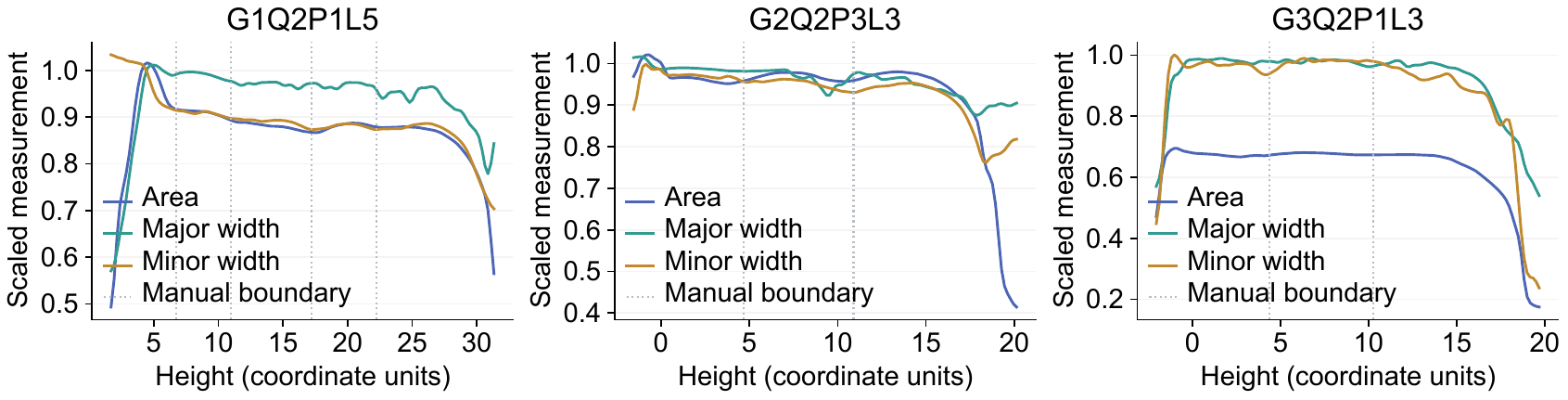}
\caption{Final-stage height profiles for the specimens in Fig.~\ref{fig:clouds}. Curves show scaled cross-section area, major width, and minor width. Dotted lines indicate manual internal boundaries for interpretation only; boundary locations are not model inputs. Shape changes need not produce a sharp minimum at a manual layer boundary.}
\label{fig:profiles}
\end{figure}

The profiles in Fig.~\ref{fig:profiles} describe how each cloud's shape changes with height. The model uses these profiles instead of the full point set. The examples also show why choosing a local minimum of cross-section area can fail: a manual boundary need not coincide with a clear minimum, and gaps in the surface can produce other minima.

\subsection{Predicting boundary heights}
For boundary $j\in\{0,\ldots,K\}$, the initial position is $j/K$, as if the layers had equal thickness. The model learns a correction to that position. Its training target is
\begin{equation}
r_j=K\left(\frac{b_j-z_0}{H}-\frac{j}{K}\right).
\end{equation}
Multiplying by $K$ expresses the correction in units of the expected layer height. For a boundary at initial position $v=j/K$, the six input features are $[v,K/5,\mathbf{1}_{j=0},\mathbf{1}_{j=K},v(1-v),1/K]$. These specify relative position, layer count, whether the boundary is the bottom or top, and two further functions of position and count. We add the five overall shape features. From each profile channel, we take 32 values at indices $0,4,\ldots,124$. We also take five values near the initial boundary position, at $\operatorname{round}(127v)+[-8,-4,0,4,8]$. Indices are clipped to $[0,127]$, retaining repeated indices at the ends. The 11 channels give $6+5+11(32+5)=418$ features in total.

The tree model using the height profiles is called \emph{profile trees}. We train one Extra-Trees model~\cite{geurts2006} for all boundary positions and layer counts. It has 200 trees, a minimum leaf size of three training rows, 80\% of features available at each split, and seed 2026. Each boundary supplies one training row with equal weight. Specimens are not equally weighted during tree training, and scans with more boundaries supply more rows. The predicted position is $\hat u_j=j/K+\hat r_j/K$. We sort the $K+1$ positions used by the scan, $j=0,\ldots,K$, from bottom to top. If predicted boundaries cross, sorting reassigns their indices. We do not clip positions to $[0,1]$ or enforce a minimum gap. Coincident positions therefore give zero thickness. Finally, $\hat b_j=z_0+H\hat u_j$ converts positions back to the original coordinates, and $\hat h_j=\hat b_j-\hat b_{j-1}$ gives layer thickness.

\subsection{CNNs with separate and shared outputs}
The CNN with separate outputs has 15,590 parameters. Its three 1D convolution layers have 16, 24, and 24 channels, kernel size five, dilation one, two, and four, and GELU activations. Adaptive average pooling retains eight height positions. A 48-unit GELU layer receives the flattened profile, five shape features, and $K/5$. Six separate outputs predict corrections for boundary indices $j=0,\ldots,5$. The loss mask, $\mathbf{1}_{j\leq K}$, trains only the outputs used by that scan. G2/G3 scans contain at most three layers, so they provide no training labels for outputs 4 and 5. Both outputs are nevertheless used when testing five-layer G1 scans. Comparing this CNN with trees across all tested layer counts therefore also compares different amounts of supervision for the tested boundary indices.

Both CNNs use smooth L1 loss with transition 0.1. Training uses AdamW with learning rate 0.002, weight decay 0.01, dropout 0.1, and gradient-norm clipping at two. We run 200 full-batch epochs and initialise the output layers at zero. The loss is averaged over valid boundaries within each scan and then over scans within each specimen, giving specimens equal weight. We standardise profile channels using the training scans and grid positions. Scalar inputs are standardised using the training scans, with $10^{-6}$ added to each standard deviation. The settings are fixed for seeds 2026--2028.

We also test a CNN that uses one shared output to predict each boundary in turn. It has the same encoder. Its 48-unit layer receives 192 encoded profile values, five standardised shape features, and the six boundary features defined above. The six boundary features keep their stated scales. Replacing the six separate outputs with one scalar output gives 15,585 parameters. The loss weights and sorting rule are unchanged. Every boundary now trains the same output function. This removes unused output slots, but whether the model works on new shapes or layer counts still requires testing.

\section{Repeated layer measurements}
\label{app:tracking}
\begin{figure}[!htb]
\centering
\includegraphics[width=.90\linewidth]{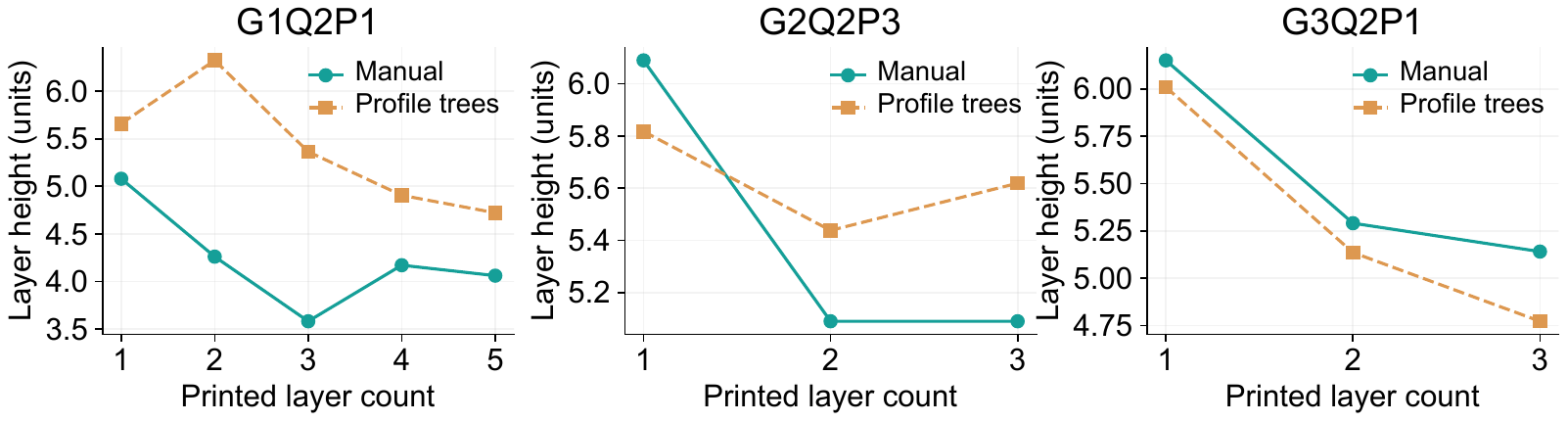}
\caption{Manual and predicted first-layer heights across printing stages for the specimens in Fig.~\ref{fig:clouds}. All scans of each shown specimen are excluded from its model training. Each scan is processed separately, so the curves describe repeated measurements rather than forecasts. Heights remain in original coordinate units.}
\label{fig:tracking}
\end{figure}

Figure~\ref{fig:tracking} shows agreement in the G3 example and a failure at stage two in G1. Changes between scans may also come from alignment, scale, or manual marking; they cannot all be attributed to material compression.

\bibliographystyle{spiebib}
\bibliography{references}
\end{document}